\documentclass[10pt,twocolumn,letterpaper]{article}
\usepackage[pagenumbers]{cvpr}
\usepackage{amsmath,amssymb,amsthm}
\usepackage{booktabs,multirow,tabularx,array}
\usepackage{graphicx}
\usepackage{xcolor}
\usepackage{microtype}
\usepackage{enumitem}
\usepackage{algorithm}
\usepackage{algpseudocode}
\definecolor{cvprblue}{rgb}{0.21,0.49,0.74}
\usepackage[pagebackref,breaklinks,colorlinks,allcolors=cvprblue]{hyperref}
\usepackage[capitalize,nameinlink,noabbrev]{cleveref}
\newtheorem{proposition}{Proposition}
\newtheorem{lemma}{Lemma}

\theoremstyle{definition}

\crefname{proposition}{Proposition}{Propositions}
\crefname{lemma}{Lemma}{Lemmas}
\crefname{definition}{Definition}{Definitions}
\def\confName{CVPR}
\def\confYear{2027}
\graphicspath{{figures/}}
\hypersetup{pdftitle={From Model Points to Capability Surfaces: Efficient Training-Free Interpolation via Speculative Decoding},pdfauthor={Zhi-Kai Chen, Mohan Ding, Wei-Xiang Mao, Jian-Dong Liu, De-Chuan Zhan, Han-Jia Ye}}

\DeclareMathOperator{\KL}{KL}
\DeclareMathOperator{\TV}{TV}
\DeclareMathOperator{\clip}{clip}
\DeclareMathOperator*{\argmin}{arg\,min}
\DeclareMathOperator*{\argmax}{arg\,max}

\newcommand{\cV}{\mathcal{V}}

\newcommand{\cS}{\mathcal{S}}
\newcommand{\cD}{\mathcal{D}}

\newcommand{\specinterpfirsttitleline}{From Model Points to Capability Surfaces:}
\newsavebox{\specinterptitlelinebox}
\newcommand{\specinterptitlelogo}{%
  \sbox{\specinterptitlelinebox}{\specinterpfirsttitleline}%
  \raisebox{\dimexpr .5\ht\specinterptitlelinebox-.5\dp\specinterptitlelinebox-.5\height\relax}[0pt][0pt]{%
    \includegraphics[height=1.0em,trim=300bp 246bp 302bp 246bp,clip]{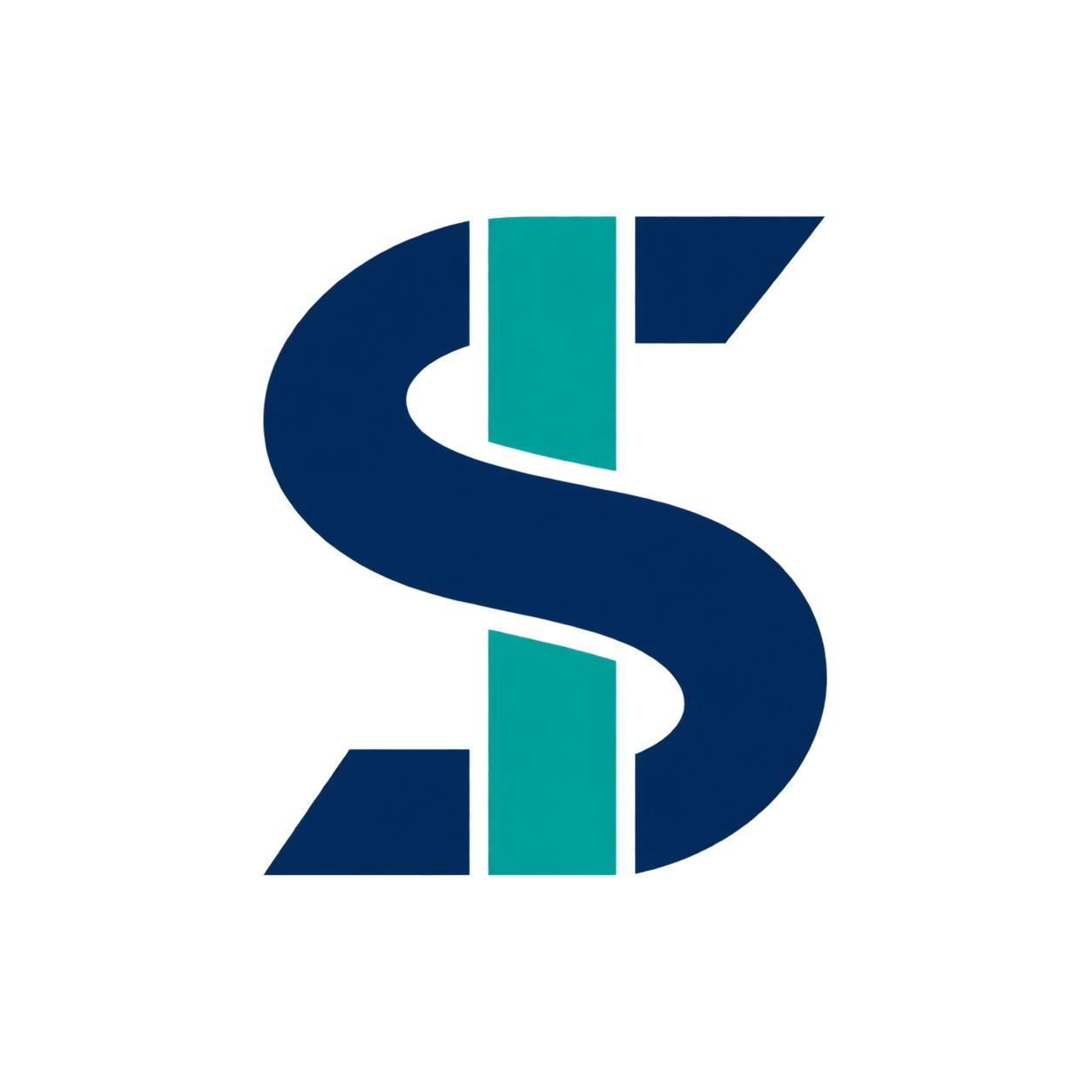}}}
\title{\specinterptitlelogo\hspace{0.45em}%
  \specinterpfirsttitleline\\
  Efficient Training-Free Interpolation via Speculative Decoding}
\author{%
  Zhi-Kai~Chen$^{1,2}$\hspace{0.38em}%
  Mohan~Ding$^{3}$\hspace{0.38em}%
  Wei-Xiang~Mao$^{1,2}$\hspace{0.38em}%
  Jian-Dong~Liu$^{4}$\hspace{0.38em}%
  De-Chuan~Zhan$^{1,2}$\hspace{0.38em}%
  Han-Jia~Ye$^{1,2}$\\[0pt]
  {\normalsize $^{1}$School of Artificial Intelligence, Nanjing University}\\
  {\normalsize $^{2}$National Key Laboratory for Novel Software Technology, Nanjing University}\\
  {\normalsize $^{3}$The University of Warwick \qquad $^{4}$SinapisAI}}
\makeatletter
\patchcmd{\@maketitle}{\vskip .375in}{\vskip .19in}{}{}
\patchcmd{\@maketitle}{\vspace*{24pt}}{\vspace*{11pt}}{}{}
\patchcmd{\@maketitle}{\vspace*{12pt}}{\vspace*{1pt}}{}{}
\g@addto@macro\@maketitle{\begin{minipage}{\textwidth}
\captionsetup{type=figure}
\centering
\includegraphics[width=\textwidth]{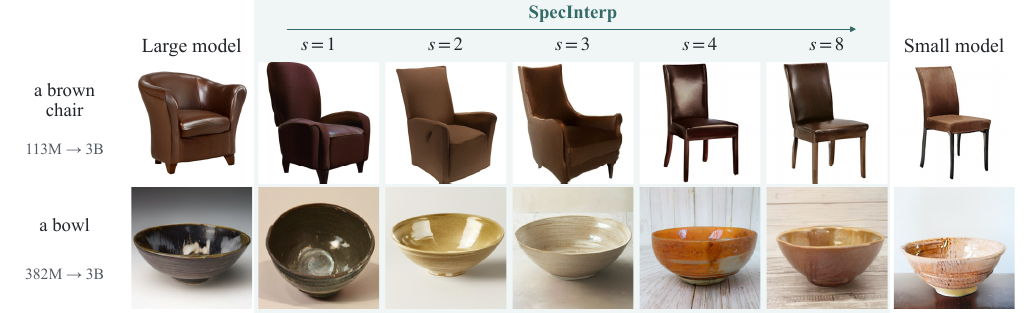}
\caption{\textbf{Two frozen models, more inference-time choices.}
Users may need higher quality than a small model offers while facing a latency
budget that excludes a larger model. SpecInterp expands the available
speed--quality trade-offs by interpolating between two frozen models at inference
time, without training additional models. The examples illustrate how
interpolation strength $s$ adjusts generation behavior, with larger $s$ favoring
the small model's proposals over fidelity to the large model.}
\label{fig:teaser}
\end{minipage}
\par\vspace{8pt}
}
\makeatother
\begin{document}
\maketitle
\begin{abstract}
Existing model families typically consist of a small number of discrete pretrained models.
Users seek flexible trade-offs between inference speed and model performance to suit their applications, but the available model variants offer limited choices.
Training additional models to expand these choices is costly, constraining further expansion of model families.
We therefore seek to broaden the speed--performance trade-offs attainable from frozen models, which together form the model family's capability surface.
Such an expansion poses two questions that existing interpolation methods do not adequately address in a training-free setting: how can tolerated quality loss accelerate inference, and toward which generation behavior should fidelity be relaxed?
Speculative decoding verifies draft proposals in parallel while preserving the larger model's distribution.
Moving the sampling distribution toward the smaller model increases acceptance, amortizing verification over more output tokens and enabling faster inference.
We propose SpecInterp, a training-free distribution-interpolation method that expands the speed--quality choices available from frozen model families through a KL--TV objective balancing target fidelity against draft acceptance.
SpecInterp expands the capability surface, achieving 12.51\% larger speed--quality coverage area on LlamaGen and 7.81\% on FlexAR in pairwise comparisons against each task's strongest baseline.
Our code is available at \url{https://github.com/FastFwdAI/SpecInterp}.

\end{abstract}
\section{Introduction}
\label{sec:intro}
Model families offer users a choice of pretrained model sizes, each with its own inference cost and output quality~\cite{chen2020pixels,sun2024llamagen,tian2024var,yu2025rar,gao2026ordered}. Users have diverse requirements for inference speed and output quality, creating demand for a broad range of trade-offs between the two~\cite{yu2019slimmable,cai2020onceforall}. However, these requirements span a broader range of speed--quality trade-offs than the limited, discrete choices offered by existing models can cover. A desired balance may lie between the operating points of two available model sizes.

A direct way to meet these requirements is to train more models, but training or distilling each new variant incurs substantial computational cost~\cite{hinton2015distilling,kangaslahti2026boomerang}. The diversity of user preferences makes it difficult to prepare a corresponding model for every desired trade-off during training. To describe the overall range of choices a model family can provide, we call its set of attainable speed--quality combinations the \emph{model family capability surface}. Our goal is to expand this capability surface without training additional models, offering users more speed--quality choices.

Achieving this expansion through training-free interpolation raises two challenges. First, we need an execution mechanism that turns tolerated quality loss into faster inference using existing frozen models. Weight interpolation typically retains the computation required for each token~\cite{kangaslahti2025interpolation}, while size interpolation may require prior training to align the participating models~\cite{kangaslahti2026boomerang}. Second, we need a principled direction for adjusting the generation distribution. Allowing departure from the larger model does not determine which alternative distributions support cheaper inference. The adjustment must therefore favor computational savings while retaining control over fidelity to the larger model.

Since a model family already contains generators with different computational costs, a natural route is to rely more on a smaller model when users permit reduced fidelity to the larger one. Speculative decoding provides an execution mechanism for such collaboration~\cite{stern2018blockwise,xia2024survey,teng2025sjd}. A smaller draft model proposes tokens, and a larger target model verifies multiple candidate positions in parallel~\cite{leviathan2023fast,chen2023accelerating}. Accepting several proposals amortizes the larger model's computation across multiple outputs. Standard speculative sampling preserves the larger model's output distribution through exact verification and rejection correction.

Relaxed speculative decoding allows departures from the larger model's distribution~\cite{so2025grouped,li2026annealed,hao2026cactus,wang2026diversed}. Without relaxation, exact speculative sampling preserves that distribution. As fidelity is relaxed, moving the sampling distribution toward the smaller model increases draft acceptance and creates opportunities for further acceleration. At full relaxation, every token is drawn from the smaller model without correction, so generation follows the smaller model's distribution. The key question is how to choose intermediate distributions that balance fidelity to the larger model against acceptance of the smaller model's proposals.

We propose SpecInterp, a training-free distribution-interpolation method that provides an inference-time knob for trading generation quality against speed. Adjusting this knob relaxes fidelity to the larger model and favors greater draft acceptance, enabling faster generation when some quality loss is acceptable. A KL--TV objective governs this adjustment by balancing fidelity to the larger model with alignment to the smaller model, selecting the interpolation distribution for each knob setting. Speculative sampling realizes the selected distributions using frozen models. Varying the knob setting and model pair expands the model family's speed--quality capability surface without training additional models or updating the parameters of any existing models.

We evaluate SpecInterp on LlamaGen and FlexAR to examine how these policies expand the model family capability surface. We quantify this expansion using speed--quality coverage area, which measures the fraction of a shared evaluation window whose speed and quality requirements can be met. These comparisons connect the resulting policies to the original deployment objective: obtaining better performance within a budget or meeting a performance requirement more efficiently. Our contributions are threefold:
\begin{itemize}[leftmargin=*,labelsep=0.4em,itemsep=2pt,topsep=3pt,parsep=0pt]
\item We propose SpecInterp, a training-free distribution-interpolation method that optimizes target fidelity and draft acceptance through a KL--TV objective, providing a single inference-time control for frozen models.
\item We derive the objective's unique minimizer in normalized clipped-ratio form, characterize its fidelity--acceptance trade-off, and realize the selected node distribution through recursive speculative verification.
\item We map model family capability surfaces across model pairs and interpolation strengths in LlamaGen and FlexAR, and analyze how these collaborations contribute to their frontiers.
\end{itemize}

\section{Related work}
\label{sec:related}

\paragraph{Model interpolation.}
Weight interpolation combines corresponding parameters of compatible models to adjust their behavior. WiSE-FT interpolates between pretrained and fine-tuned weights to balance task performance and robustness~\cite{wortsman2022robust}, while Model Soups averages multiple fine-tuned models to improve accuracy without increasing inference cost~\cite{wortsman2022soups}. Continuous language-model interpolation combines low-rank weight updates from fine-tuned anchors to control generation attributes~\cite{kangaslahti2025interpolation}. These approaches retain the underlying architecture and its per-token computation, so changing the interpolation weights does not itself trade generation quality for faster inference. Size interpolation can change inference cost: Boomerang Distillation reconstructs intermediate sizes by reinserting teacher layers into an aligned distilled student~\cite{kangaslahti2026boomerang}. Although reconstruction requires no further training, the prerequisite teacher--student alignment prevents direct application to independently trained frozen models without an additional alignment stage. SpecInterp expands the speed--quality choices of frozen model families through output-distribution interpolation coupled with speculative decoding.

\paragraph{Speculative decoding.}
Speculative decoding verifies draft tokens in parallel~\cite{cai2024medusa,li2024eagle} and corrects rejections to preserve the target distribution~\cite{leviathan2023fast,chen2023accelerating}. SpecInfer evaluates branching candidate sequences using tree attention~\cite{miao2024specinfer} and provides our lossless reference. Our lossy comparisons cover acceptance relaxation, distribution mixing, and model collaboration. Lenience rescales draft probabilities in the acceptance test to increase acceptance~\cite{leviathan2023fast}. Cactus optimizes a sampled candidate's acceptance under a divergence constraint~\cite{hao2026cactus}; our comparison uses a multi-candidate adaptation. We evaluate a static variant of DIVERSED~\cite{wang2026diversed} by sweeping a scalar draft--target mixing weight. Speculative Cascades implements deferral through speculative execution~\cite{narasimhan2025cascades}, and we evaluate its difference-rule variant.
LANTERN~\cite{jang2025lantern} and LANTERN++~\cite{park2025lanternpp} exploit the interchangeability of visually similar latent tokens to relax speculative verification, tying their relaxation mechanisms to visual token representations.

SpecInterp interpolates output distributions from compatible frozen models to expand inference-time choices across a model family. The clipped law sets the fidelity--acceptance trade-off, while recursive verification realizes that law across candidate rejections. Our evaluation measures capability surface expansion, quality under latency budgets, and model-pair contributions, and isolates distribution construction under a shared verifier.

\section{Preliminaries and problem formulation}
\label{sec:preliminaries}

Given a condition and a family of compatible frozen generators, the task is to produce an output within a latency budget and quality requirement. An inference policy selects the participating models and sampling procedure; its complete execution determines the resulting speed--quality choice.

\subsection{Autoregressive sampling}
\label{subsec:sampling}
An autoregressive generator~\cite{vaswani2017attention,ramesh2021zeroshot} represents an output by tokens $x_{1:N}\in\cV^N$, conditioned on $c$:
\begin{equation}
 P(x_{1:N}\mid c)=\prod_{t=1}^{N}p_t(x_t\mid x_{<t},c).
 \label{eq:ar-factorization}
\end{equation}
Here $N$ is the output length and $\cV$ is a finite vocabulary. A fixed decoder maps the tokens to the output~\cite{oord2017neural,esser2021taming}, and $p_t$ includes guidance and temperature transformations~\cite{ho2022classifierfree,sun2024llamagen}.

To accelerate this sequential generation, speculative decoding uses a smaller draft model to propose tokens for the larger target model while preserving the target's output distribution~\cite{leviathan2023fast,chen2023accelerating}. The draft supplies conditional laws $q_t$ over the same vocabulary and receives the same condition $c$. Starting from the committed prefix, it autoregressively proposes a block of $\gamma$ tokens. One causal target pass evaluates the distributions at all draft positions and the position following the block, allowing several tokens to be emitted per target pass. Candidates are verified in order. At each reached position, let $p$ and $q$ denote the two laws at the same prefix. A candidate $x\sim q$ is accepted with probability
\begin{equation}
 a(x)=\min\!\left\{1,\frac{p(x)}{q(x)}\right\}.
 \label{eq:standard-spec-accept}
\end{equation}
At the first rejection, a replacement is drawn from
\begin{equation}
 r(y)=\frac{(p(y)-q(y))_+}{\sum_{z\in\cV}(p(z)-q(z))_+},
 \label{eq:standard-spec-residual}
\end{equation}
where $(z)_+=\max\{z,0\}$; a zero denominator means rejection has probability zero. The accepted prefix and replacement are committed, and the remaining draft tokens are discarded. If all $\gamma$ candidates are accepted, one additional token is sampled from the target conditional after the block. The next round starts from the updated prefix, and generation stops after $N$ committed tokens. Appendix~\ref{app:spec-consistency} proves that this procedure preserves Equation~\ref{eq:ar-factorization}.

\subsection{Model family capability surfaces}
Let $F=\{f_1,\ldots,f_J\}$ be a family of $J$ compatible frozen models, ordered by size. An inference policy $a$ specifies the participating models, distribution control, and complete sampling procedure. The admissible policies $\mathcal A(F)$ include the original autoregressive models and collaborative policies $a_{ij,s,\psi}$ with smaller draft $f_i$, larger target $f_j$ ($i<j$), strength $s\geq0$, and execution settings $\psi$.

Fix the evaluation task $\cD$, hardware $H$, and protocol $\Pi$, including the memory ceiling and auxiliary quality requirements. Write $L(a)$ for mean token-generation latency in seconds per output and $Q(a)$ for the primary quality score, oriented so that larger is better. The \emph{model family capability surface} is
\begin{equation}
 \begin{split}
 \cS_{\cD,H,\Pi}(F;\mathcal A)=\bigl\{&\bigl(L(a),Q(a)\bigr):\\
 &a\in\mathcal A(F),\ a\text{ is feasible}\bigr\}.
 \end{split}
 \label{eq:surface}
\end{equation}
Its effective frontier contains points for which no other admissible policy is both at least as good and at least as fast, with one strict improvement. A finite parameter sweep measures a subset of this surface.

A policy covers an intermediate model when it meets a prespecified quality tolerance with no greater latency under the same memory ceiling. The covered model is excluded from the pair constructing that policy. For a latency budget $b$, calibration selects
\begin{equation}
 \begin{alignedat}{2}
 \widehat a(b)={}&\argmax_{a\in\mathcal C}\quad &&\widehat Q(a)\\
 &\text{subject to}\quad &&\widehat L(a)\leq b,
 \end{alignedat}
 \label{eq:selection}
\end{equation}
from a finite feasible candidate set $\mathcal C$, where $\widehat Q$ and $\widehat L$ are quality and latency estimates from calibration samples. Selection is frozen before independent test generation.

\begin{figure*}[!t]
\centering
\includegraphics[width=\textwidth]{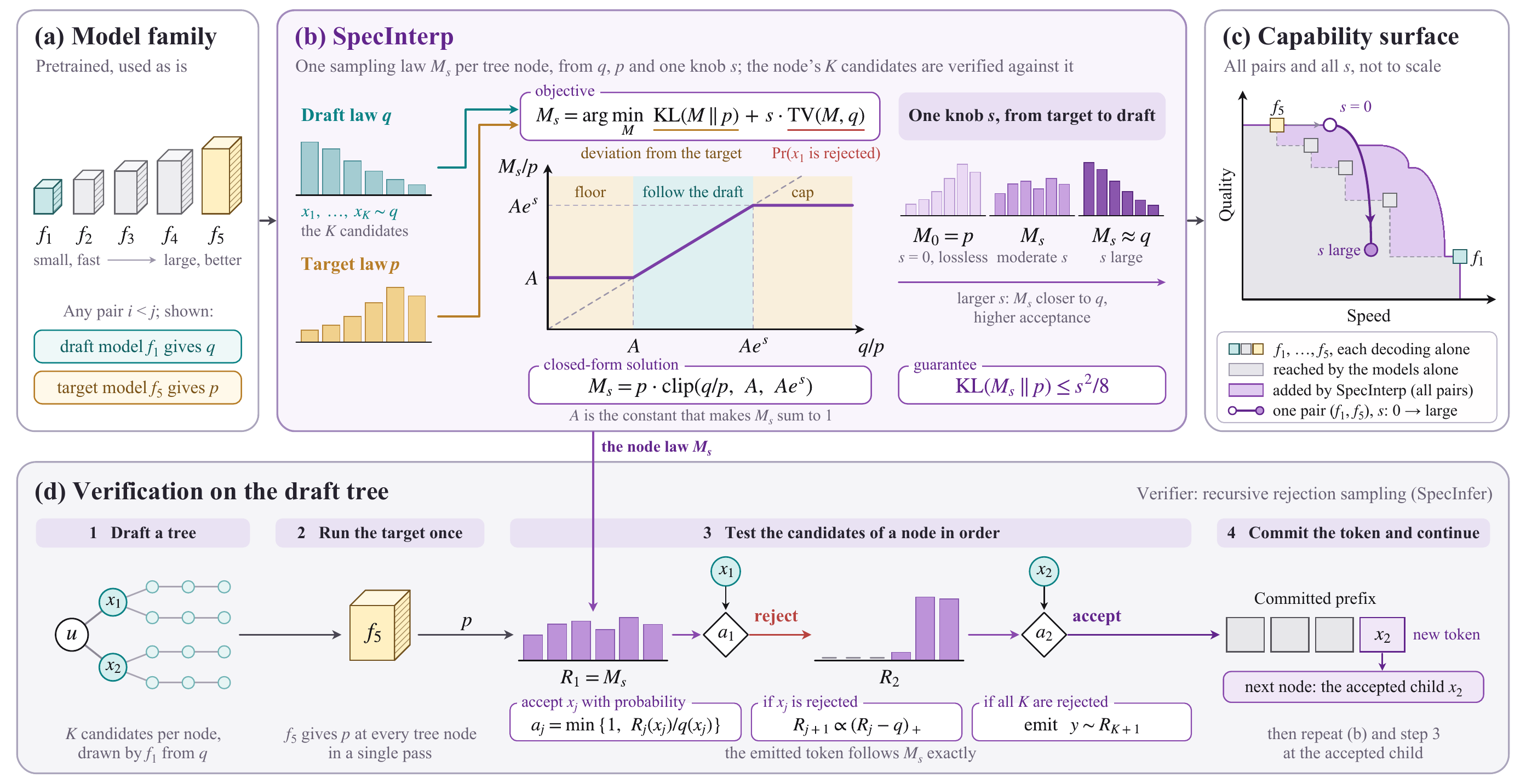}
\caption{Overview of SpecInterp. (a) A frozen model family supplies draft--target pairs. (b) The KL--TV objective constructs a clipped node law $M_s$ from draft $q$ and target $p$, with strength $s$ balancing target fidelity and draft acceptance. (c) Sweeping model pairs and strengths builds the family's speed--quality capability surface. (d) The draft proposes a tree, the target evaluates its nodes in parallel, and recursive rejection sampling realizes $M_s$. Accepted tokens extend the committed prefix, and verification continues along the selected branch.}
\label{fig:method}
\end{figure*}

\subsection{Quantifying capability surface expansion}
\label{subsec:area}
We quantify capability surface expansion by the speed--quality requirements covered by measured feasible configurations. We call this metric the \emph{speed--quality coverage area} and compute it using the established two-dimensional hypervolume indicator~\cite{zitzler2007hypervolume}. For each feasible operating point, speed is token-generation throughput $v=N/L$ in token/s, where $N$ is the fixed number of generated tokens per output and quality $Q$ is oriented so that larger is better. For each benchmark, a single evaluation window $[v_-,v_+]\times[Q_-,Q_+]$ defines the speed and quality requirements considered in the comparison. Linear normalization and clipping to $[0,1]$ give coordinates $\tilde v$ and $\tilde Q$; every method uses the same window.

For a set $S$ of measured feasible points, its normalized coverage area is
\begin{equation}
 A(S)=\operatorname{area}\!\left(
 \bigcup_{a\in S}[0,\tilde v_a]\times[0,\tilde Q_a]
 \right).
 \label{eq:area}
\end{equation}
Thus $A(S)\in[0,1]$ measures the fraction of the evaluation window whose minimum speed and quality requirements can be met by at least one configuration. The rectangle union forms a staircase.

For a pairwise comparison, let $S_0$ contain the two participating models' standalone AR points, and let $S_m$ contain method $m$'s points. Its additional coverage area is
\begin{equation}
 \Delta A_m=A(S_0\cup S_m)-A(S_0).
 \label{eq:area-gain}
\end{equation}
The common $S_0$ isolates the choices added beyond existing inference options. Both quantities depend on the evaluation window~\cite{ishibuchi2017reference}; we compare methods within matched configuration pools and retain budget-specific gaps to locate their advantages. Appendix~\ref{app:area} specifies normalization, exact calculation, and uncertainty reporting.

\section{SpecInterp: training-free distribution interpolation}
\label{sec:method}

Figure~\ref{fig:method} outlines SpecInterp. A frozen model pair supplies draft law $q$ and target law $p$ (a). The KL--TV objective constructs a clipped law $M_s$, balancing target fidelity against draft acceptance through $s\geq0$ and recovering lossless sampling at $s=0$ (b). One target pass evaluates the draft tree; recursive rejection sampling realizes $M_s$ at each reached internal node (d). Sweeping pairs and strengths expands the model family's speed--quality capability surface (c).

\subsection{From draft acceptance to distribution control}
\label{subsec:objective}
Fix a prefix with frozen target law $p$ and draft law $q$, and let the sampler output $M\in\Delta_p=\{M\in\Delta(\cV):M\ll p\}$ in place of $p$. Fidelity is measured by the Kullback--Leibler divergence $\KL(M\Vert p)$~\cite{cover2006information}, and single-candidate acceptance provides an efficiency proxy~\cite{leviathan2023fast,chen2023accelerating}.

\begin{lemma}[Single-candidate acceptance]
\label{lem:acceptance}
Among samplers that output $M$ by accepting a candidate $x\sim q$ or drawing a correction, the maximum acceptance probability is
\begin{equation}
 \beta_1(M)=\sum_y\min\{M(y),q(y)\}=1-\TV(M,q),
 \label{eq:acceptance}
\end{equation}
where $\TV(M,q)=\tfrac12\sum_y|M(y)-q(y)|$. Equations~\ref{eq:standard-spec-accept} and~\ref{eq:standard-spec-residual} with $M$ in place of $p$ attain this bound.
\end{lemma}

Under this rule, the acceptance probability equals the overlap between $M$ and $q$ (Appendix~\ref{app:verification}). SpecInterp balances this overlap against fidelity with a single weight:
\begin{equation}
 M_s=\argmin_{M\in\Delta_p}
 \bigl[\KL(M\Vert p)+s\,\TV(M,q)\bigr],\quad s\geq0.
 \label{eq:tilt-objective}
\end{equation}
The strength $s$ prices acceptance in units of divergence, and for $s>0$ the same $M_s$ maximizes $\beta_1(M)-\KL(M\Vert p)/s$.

\subsection{Optimal interpolation and fidelity control}
\label{subsec:target}

\begin{proposition}[Optimal clipped law]
\label{prop:clipped-optimum}
For finite $s\geq0$, Equation~\ref{eq:tilt-objective} has a unique minimizer. On the support of $p$ it is
\begin{subequations}\label{eq:clipped-target}
\begin{align}
 M_s(y)&=p(y)\clip\!\left(\frac{q(y)}{p(y)},A,Ae^s\right),\label{eq:clipped-law}\\
 \sum_yM_s(y)&=1,\qquad A\in[e^{-s},1],\label{eq:clipped-normalization}
\end{align}
\end{subequations}
with zero mass elsewhere, where $\clip(r,a,b)=\min\{\max\{r,a\},b\}$.
\end{proposition}

The law is read from the ratio $q(y)/p(y)$ (Figure~\ref{fig:method}b). Within the clipping band, $M_s$ copies the draft, so a first candidate in this region is always accepted. Outside it, $M_s$ is capped at $Ae^sp(y)$ or floored at $Ap(y)$; $s$ is the band's width on the log scale (Appendix~\ref{app:clip}). A sorting-based reference solver finds $A$ in $O(|\cV|\log|\cV|)$ time (Appendix~\ref{app:numerics}).

\begin{proposition}[Controlled local trade-off]
\label{prop:local-control}
For fixed $p,q$, $M_0=p$, and both $\beta_1(M_s)$ and $\KL(M_s\Vert p)$ are nondecreasing in $s$. For $s>0$, $M_s$ is Pareto optimal for maximizing $\beta_1$ and minimizing KL. Moreover,
\begin{equation}
 \KL(M_s\Vert p)\leq\kappa(s)\leq\min\{s,s^2/8\},
 \label{eq:local-kl-bound}
\end{equation}
where $\kappa(0)=0$ and, for $s>0$, $\kappa(s)=c_s-1-\log c_s$ with $c_s=s/(1-e^{-s})$.
\end{proposition}

For fixed $p,q$, raising $s$ never lowers single-candidate acceptance. At positive $s$, no other law achieves at least as much acceptance with smaller target-relative KL. The local divergence stays at most $s^2/8$ nats, giving quadratic fidelity control near the lossless endpoint (Appendices~\ref{app:monotonicity} and~\ref{app:kl-bound}).

\subsection{Verification and sequence-level guarantees}
\label{subsec:execution}
The guarantee concerns $M_s$, so the sampler must emit exactly this law. On the draft tree (Figure~\ref{fig:method}d), a node $u$ is a prefix with $K_u$ candidate children drawn iid from $q_u$. One target pass with ancestor-only attention supplies $p_u$ at every node. The clipped law $M_{s,u}$ is constructed once before inspecting the children. Recursive rejection sampling tests them in a value-independent order, starting from $R_1=M_{s,u}$:
\begin{subequations}\label{eq:verification}
\begin{align}
 a_j(x_j)&=\min\!\left\{1,\frac{R_j(x_j)}{q_u(x_j)}\right\},\label{eq:verify-accept}\\
 R_{j+1}(y)&=\frac{(R_j(y)-q_u(y))_+}{Z_j},\label{eq:verify-residual}
\end{align}
\end{subequations}
where $Z_j=\sum_y(R_j(y)-q_u(y))_+$. The residual is updated only after rejection; zero $Z_j$ makes rejection impossible. If every child is rejected, the token is drawn from the final residual. With one child and $R_1=p_u$, this is the rule of Section~\ref{subsec:sampling}.

\begin{algorithm}[t]
\small
\caption{SpecInterp with speculative tree execution}
\label{alg:tilt}
\begin{algorithmic}[1]
\Require Frozen draft and target, condition $c$, length $N$, tree settings $\psi$, strength $s$
\State Initialize committed prefix $S$ and both caches
\While{$|S|<N$}
  \State Draft a tree of remaining depth at most $N-|S|$
  \State Sample each parent's children iid from $q_u$
  \State Evaluate $p_u$ with ancestor-only attention
  \State Set $u$ to the root
  \While{$|S|<N$}
    \If{$u$ has no candidate child}
      \State Append a sample from $p_u$ to $S$; \textbf{break}
    \EndIf
    \State Construct $M_{s,u}$ using Equation~\ref{eq:clipped-target}
    \State Apply Equation~\ref{eq:verification} with $R_1=M_{s,u}$
    \If{a child $v$ is accepted}
      \State Append its token to $S$; set $u\gets v$
    \Else
      \State Append a final-residual sample to $S$; \textbf{break}
    \EndIf
  \EndWhile
  \State Commit selected-path key/value states; update both caches
\EndWhile
\State Decode the $N$ committed tokens
\end{algorithmic}
\end{algorithm}

Algorithm~\ref{alg:tilt} repeats this test along the tree. Each committed token comes from an internal step, where a child is accepted or the final residual is drawn, or from a leaf step, where it is drawn from $p_u$. A residual or leaf draw ends the traversal, and both caches are updated with the committed tokens.

\begin{proposition}[Exact realization and sequence control]
\label{prop:sequence-control}
Under exact arithmetic and the causal, conditional-independence, and cache conditions in Appendix~\ref{app:history}, recursive verification emits $M_{s,u}$ at each reached internal node. Let $\mathbb P_s$ be the length-$N$ token law of Algorithm~\ref{alg:tilt}, $\mathbb P_p$ the target AR law, and $T$ the number of internal-node output steps, including residual corrections. Then
\begin{equation}
 \KL(\mathbb P_s\Vert\mathbb P_p)
 \leq\kappa(s)\,\mathbb E_s[T]\leq N\kappa(s).
 \label{eq:sequence-kl-bound}
\end{equation}
In particular, $\mathbb P_0=\mathbb P_p$.
\end{proposition}

Under these conditions, verification realizes the selected law exactly. The sequence KL is bounded by the local bound times the expected number of internal steps; target-distributed leaf steps contribute zero (Appendices~\ref{app:verification} and~\ref{app:sequence-bound}). Sweeping model pairs and $s$ supplies the policies whose measured speed--quality frontiers are evaluated in Section~\ref{sec:experiments}.

\raggedbottom
\setlength{\dbltextfloatsep}{12pt plus 2pt minus 2pt}
\setlength{\dblfloatsep}{8pt plus 2pt minus 2pt}
\section{Experiments}
\label{sec:experiments}

\subsection{Experiment setup}
\label{subsec:setup}

\paragraph{Datasets and model families.}
We evaluate speed--quality choices for class- and text-conditioned autoregressive image generation. For class-conditioned generation, we evaluate LlamaGen~\cite{sun2024llamagen}, with B, L, XL, XXL, and 3B variants, on ImageNet~\cite{russakovsky2015imagenet} to assess distribution-level image quality. For text-conditioned generation, we evaluate FlexAR~\cite{gao2026ordered}, with 113M, 382M, 1B, and 3B variants, using GenEval~\cite{ghosh2023geneval} to assess whether generated images satisfy compositional text prompts. We keep all checkpoints frozen.

\paragraph{Baselines.}
We compare against Lenience~\cite{leviathan2023fast}, Cactus~\cite{hao2026cactus}, a static variant of DIVERSED~\cite{wang2026diversed}, and Speculative Cascades~\cite{narasimhan2025cascades}. All methods share model pairs, sampling settings, and SpecInfer tree execution, with equal parameter-sweep budgets. We adapt Lenience and Cactus from single-candidate verification to recursive multi-candidate verification. Since DIVERSED's trained mixing head lacks an explicit strength knob, we replace it with an adjustable mixing weight to sweep interpolation strengths. Speculative Cascades uses its difference rule.

\paragraph{Metrics.}
Fr\'echet Inception Distance (FID)~\cite{heusel2017gans,chong2020unbiased,parmar2022aliased} measures discrepancy between generated and reference image-feature distributions, with lower values preferred; recall~\cite{kynkaanniemi2019improved} measures coverage of real-image features, with higher values preferred. GenEval Overall is the mean of its category scores, with larger values preferred. We quantify capability surface expansion using speed--quality coverage area, computed as normalized hypervolume~\cite{zitzler2007hypervolume} in Section~\ref{subsec:area}.

\smallskip
\noindent Appendix~\ref{app:evaluation} provides the experimental configurations, baseline details, and evaluation protocols.

\begin{figure*}[!t]
\centering
\includegraphics[width=\textwidth]{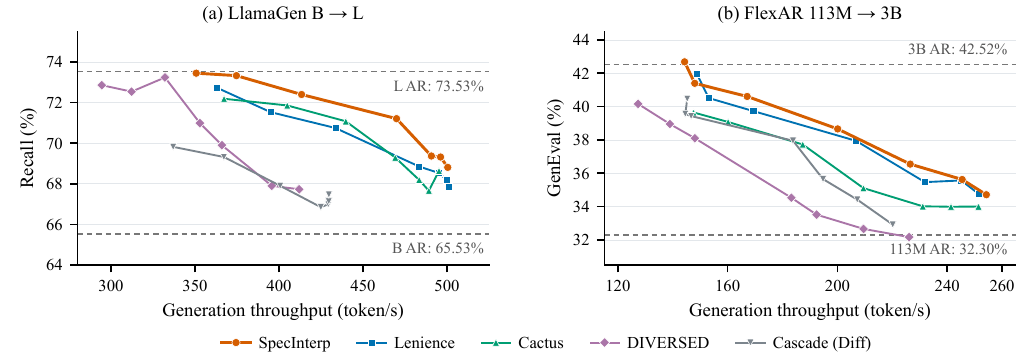}
\caption{Speed--quality trade-offs at CFG 1.5: (a) LlamaGen B$\to$L on ImageNet recall; (b) FlexAR 113M$\to$3B on GenEval. Markers denote method configurations, and lines connect parameter settings. Dashed lines indicate standalone autoregressive (AR) quality. SpecInterp expands the capability surface, with speed--quality coverage area gains of 12.51\% on LlamaGen and 7.81\% on FlexAR relative to the strongest baseline. SpecInterp thus provides a wider range of speed--quality choices from frozen model pairs.}
\label{fig:tradeoffs}
\end{figure*}

\subsection{Main result}
\label{subsec:tradeoffs}
We evaluate how SpecInterp expands the speed--quality choices available from frozen models. Pairwise comparisons quantify coverage gains over competing methods, and latency-budget comparisons assess the quality attainable within a fixed generation time budget. Family-level experiments examine how model pairing and interpolation strength shape the capability surface and identify which pairs contribute to its frontier.

\paragraph{Capability surface expansion.}
\label{subsec:recall-coverage}
We compare the capability surfaces obtained by augmenting each tested model pair with each method's configurations (Figure~\ref{fig:tradeoffs}). Every method includes the same two standalone AR endpoints. Table~\ref{tab:area} quantifies capability surface expansion through total normalized coverage area and the absolute area added beyond these endpoints. Quality is recall for LlamaGen B$\to$L and GenEval Overall for FlexAR 113M$\to$3B. SpecInterp achieves the largest total areas, 57.07\% and 53.17\%, exceeding the strongest baselines by 12.51\% and 7.81\%, respectively. Relative to the two-endpoint AR areas of 20.68\% and 2.48\%, it adds 36.40 and 50.69 percentage points. These gains measure speed--quality requirements that collaboration can meet beyond either model running independently.

\begin{table}[H]
\centering
\caption{Capability surface expansion for LlamaGen B$\to$L and FlexAR 113M$\to$3B, measured by speed--quality coverage area. $S_0$ contains the two AR endpoints and $S_m$ the method's configurations. Columns report $A(S_0\cup S_m)$ in percent and $\Delta A_m=A(S_0\cup S_m)-A(S_0)$ in percentage points. The AR row reports $A(S_0)$. Quality is recall for LlamaGen and GenEval for FlexAR.}
\label{tab:area}
\small
\setlength{\tabcolsep}{3pt}
\begin{tabular}{@{}lcccc@{}}
\toprule
& \multicolumn{2}{c}{LlamaGen} & \multicolumn{2}{c}{FlexAR} \\
\cmidrule(lr){2-3}\cmidrule(l){4-5}
Method $m$ & $A(S_0\cup S_m)$ & $\Delta A_m$ & $A(S_0\cup S_m)$ & $\Delta A_m$ \\
\midrule
AR ($S_0$) & 20.68 & --- & 2.48 & --- \\
\midrule
Lenience~\cite{leviathan2023fast} & 49.38 & 28.70 & 49.32 & 46.84 \\
Cactus~\cite{hao2026cactus} & 50.73 & 30.05 & 36.41 & 33.93 \\
DIVERSED~\cite{wang2026diversed} & 28.29 & 7.61 & 19.38 & 16.90 \\
Cascade (Diff)~\cite{narasimhan2025cascades} & 29.01 & 8.33 & 32.11 & 29.63 \\
SpecInfer~\cite{miao2024specinfer} & 21.21 & 0.53 & 9.26 & 6.78 \\
SpecInterp (Ours) & \textbf{57.07} & \textbf{36.40} & \textbf{53.17} & \textbf{50.69} \\
\bottomrule
\end{tabular}
\end{table}

\paragraph{Quality under latency budgets.}
For LlamaGen B$\to$L and FlexAR 113M$\to$3B, we set three shared generation latency budgets at 50\%, 75\%, and 100\% of the interval from the small model's standalone latency to the large model's. At each budget, we select each method's best measured configuration that meets the cap and report its FID or GenEval Overall in Table~\ref{tab:main}.

\begin{table}[H]
\centering
\caption{Best quality among evaluated configurations under each generation latency budget (seconds/image, CFG 1.5). Bold marks the best quality per budget; \textendash\ indicates that no configuration meets the budget. SpecInterp consistently achieves the best quality across both tasks and all tested latency budgets.}
\label{tab:main}
\small
\setlength{\tabcolsep}{0.8pt}
\begin{tabular}{@{}lrrr@{\hspace{5pt}}rrr@{}}
\toprule
& \multicolumn{3}{c}{LlamaGen B$\to$L} & \multicolumn{3}{c}{FlexAR 113M$\to$3B} \\
& \multicolumn{3}{c}{FID $\downarrow$} & \multicolumn{3}{c}{GenEval (\%) $\uparrow$} \\
\cmidrule(lr){2-4}\cmidrule(lr){5-7}
$\alpha$ & 0.50 & 0.75 & 1.00 & 0.50 & 0.75 & 1.00 \\
Budget (s) & 1.2361 & 1.4475 & 1.6588 & 1.4809 & 1.9795 & 2.4780 \\
\midrule
SpecInfer & -- & -- & -- & -- & 42.12 & 42.12 \\
Lenience & 15.32 & 13.98 & 11.72 & 37.95 & 41.95 & 41.95 \\
Cactus & 16.83 & 16.83 & 15.56 & 37.73 & 39.65 & 39.65 \\
DIVERSED & -- & 17.35 & 15.46 & 34.53 & 38.96 & 40.16 \\
Cascades & -- & 14.73 & 12.62 & 37.95 & 40.46 & 40.46 \\
SpecInterp (Ours) & \textbf{15.30} & \textbf{13.08} & \textbf{11.16} & \textbf{38.66} & \textbf{42.68} & \textbf{42.68} \\
\bottomrule
\end{tabular}
\end{table}

SpecInterp delivers the best quality at all six task--budget combinations. On LlamaGen, its FID decreases from 15.30 to 13.08 and 11.16 as the budget grows; the gains over Lenience are 0.02, 0.90, and 0.56 FID. The largest gain occurs at the intermediate budget, where interpolation provides a better use of the computation available between the two model endpoints. On FlexAR, SpecInterp reaches 38.66\% GenEval under the tightest budget and 42.68\% at the two larger budgets. It already attains its highest tested score at the intermediate cap. Its advantage also persists when lossless execution becomes feasible: at these larger budgets, SpecInfer scores 42.12\%, trailing SpecInterp by 0.56 points.

\begin{figure*}[!t]
\centering
\includegraphics[width=0.88\textwidth,trim=0bp 34bp 0bp 4bp,clip]{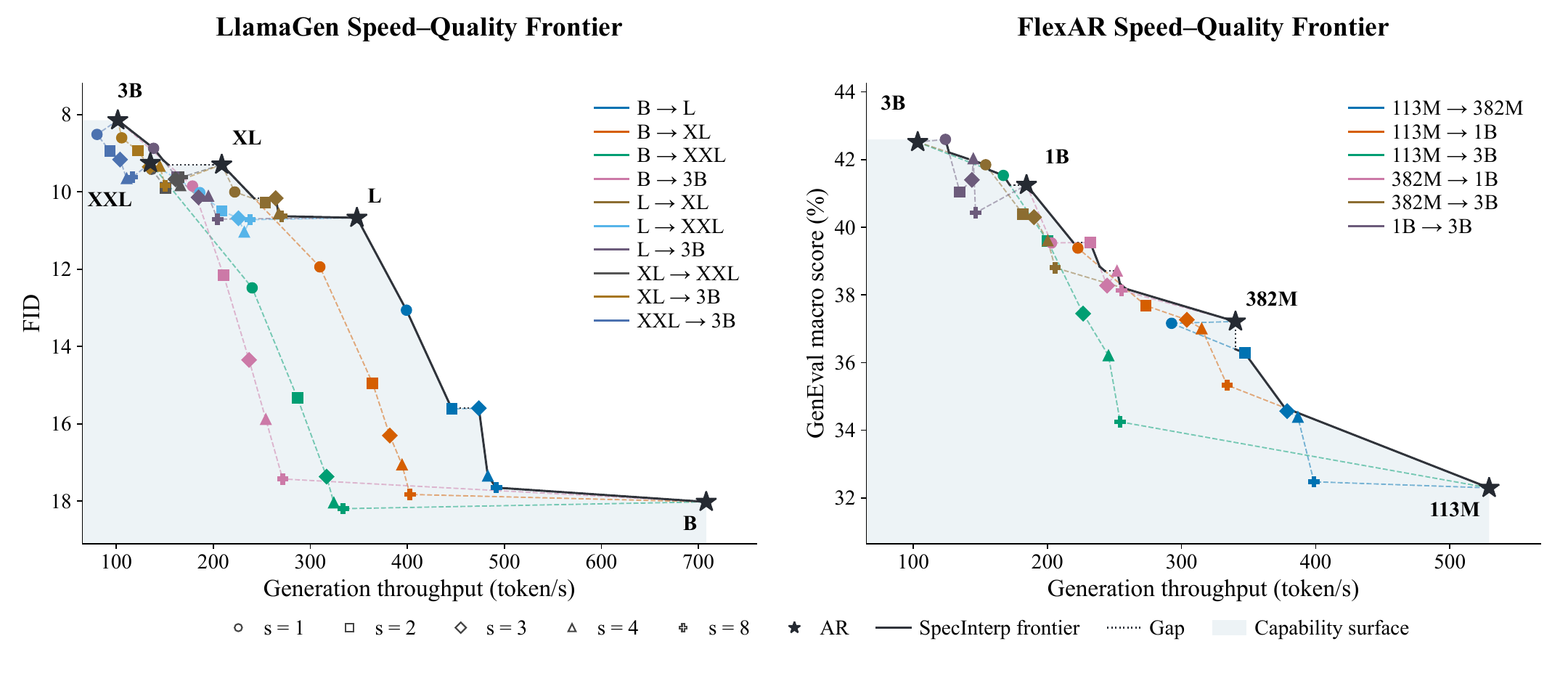}
\caption{Frontiers of the model family capability surfaces for LlamaGen (left) and FlexAR (right). Colors identify model pairs, marker shapes indicate interpolation strength, and stars denote standalone AR models. Black solid segments trace the frontier of the interpolated paths; dotted segments connect gaps. Blue shading visualizes the area beneath the displayed frontier. The LlamaGen FID axis is inverted.}
\label{fig:coverage}
\end{figure*}

\paragraph{Family-level capability surfaces.}
\label{subsec:coverage}
Interpolation strength and model pairing provide two complementary controls for expanding the model family capability surface. We sweep five strengths across all ten LlamaGen pairs and six FlexAR pairs, producing 50 and 30 collaborative configurations from the frozen checkpoints (Figure~\ref{fig:coverage}). Within a pair, adjusting strength changes the balance between speed and quality; across pairs, changing the participating models shifts the operating range. The measured configurations show that different model pairs provide competitive operating points in different speed--quality regimes.

\paragraph{Which pairs contribute to the frontier?}
For pair $p$, let $\mathcal{F}_p$ contain its solid frontier segments and let $x_j^-$ and $x_j^+$ be segment $j$'s throughput endpoints. We define its share as
\begin{equation}
C_p=100\,\frac{\sum_{j\in\mathcal{F}_p}(x_j^+-x_j^-)}
{\sum_q\sum_{j\in\mathcal{F}_q}(x_j^+-x_j^-)}.
\label{eq:frontier-contribution}
\end{equation}
Dotted gaps are excluded; AR connectors belong to the pair that supplies them.

\begin{table}[H]
\centering
\caption{Model-pair contributions to capability surfaces. Each pair's contribution is the summed throughput span of its solid frontier segments divided by that of all solid frontier segments.}
\label{tab:frontier-contribution}
\small
\setlength{\tabcolsep}{4pt}
\begin{tabular}{@{}lrlr@{}}
\toprule
\multicolumn{2}{c}{LlamaGen} & \multicolumn{2}{c}{FlexAR} \\
\cmidrule(lr){1-2}\cmidrule(lr){3-4}
Pair & Share (\%) & Pair & Share (\%) \\
\midrule
B$\to$L & 66.27 & 113M$\to$1B & 53.32 \\
L$\to$XL & 16.73 & 382M$\to$3B & 29.33 \\
L$\to$3B & 9.32 & 113M$\to$382M & 10.00 \\
B$\to$XL & 6.63 & 113M$\to$3B & 4.07 \\
B$\to$3B & 1.06 & 382M$\to$1B & 2.53 \\
Other 5 pairs & 0.00 & 1B$\to$3B & 0.75 \\
\bottomrule
\end{tabular}
\end{table}

\begin{table*}[!t]
\centering
\caption{Acceptance and throughput at calibrated mean $\KL(M\Vert p)$ budgets. Accepted length is the expected number of accepted draft tokens per replay round. TPS denotes token/s. We evaluate each method's accepted length and throughput under different KL thresholds. SpecInterp achieves higher acceptance and throughput than both baselines across all tested model pairs and KL budgets.}
\label{tab:mechanisms}
\small
\setlength{\tabcolsep}{2.5pt}
\begin{tabular*}{\textwidth}{@{\extracolsep{\fill}}llcccccccc@{}}
\toprule
\multicolumn{1}{c}{\multirow{2}{*}{Model pair}} & \multicolumn{1}{c}{\multirow{2}{*}{Method}} & \multicolumn{2}{c}{$\mathrm{KL}=0.10$} & \multicolumn{2}{c}{$\mathrm{KL}=0.15$} & \multicolumn{2}{c}{$\mathrm{KL}=0.20$} & \multicolumn{2}{c}{$\mathrm{KL}=0.25$} \\
\cmidrule(lr){3-4}\cmidrule(lr){5-6}\cmidrule(lr){7-8}\cmidrule(l){9-10}
& & Accepted length & TPS & Accepted length & TPS & Accepted length & TPS & Accepted length & TPS \\
\midrule
\multirow{3}{*}{\shortstack[l]{LlamaGen\\B$\to$L}} & DIVERSED & 2.963 & 350.1 & 3.211 & 371.0 & 3.437 & 390.0 & 3.647 & 408.0 \\
 & Lenience & 3.179 & 424.1 & 3.416 & 446.9 & 3.612 & 466.0 & 3.779 & 482.3 \\
 & SpecInterp & \textbf{3.300} & \textbf{435.4} & \textbf{3.533} & \textbf{457.6} & \textbf{3.711} & \textbf{474.5} & \textbf{3.848} & \textbf{487.5} \\
\midrule
\multirow{3}{*}{\shortstack[l]{FlexAR\\113M$\to$3B}} & DIVERSED & 1.900 & 136.8 & 2.062 & 144.3 & 2.214 & 151.2 & 2.361 & 157.9 \\
 & Lenience & 2.220 & 167.5 & 2.425 & 177.8 & 2.600 & 186.7 & 2.761 & 194.8 \\
 & SpecInterp & \textbf{2.341} & \textbf{174.2} & \textbf{2.572} & \textbf{185.6} & \textbf{2.772} & \textbf{195.4} & \textbf{2.934} & \textbf{203.5} \\
\bottomrule
\end{tabular*}
\end{table*}

Frontier contributions concentrate in a small subset of pairs (Table~\ref{tab:frontier-contribution}). In LlamaGen, B$\to$L contributes 66.27\% of the displayed frontier's throughput span and L$\to$XL contributes 16.73\%; five of the ten pairs contribute zero. In FlexAR, 113M$\to$1B and 382M$\to$3B contribute 53.32\% and 29.33\%. The smallest-to-largest pair contributes 1.06\% in LlamaGen and 4.07\% in FlexAR. Thus, the pairs spanning the largest size gap have a small share of the family frontier, while collaborations involving intermediate models supply most of it. Pair selection is consequently central to expanding the model family capability surface.

\subsection{Ablation study}
\label{subsec:ablations}
\paragraph{Distribution design.}
SpecInterp achieves the highest accepted length and estimated throughput at every KL budget on both LlamaGen B$\to$L and FlexAR 113M$\to$3B (Table~\ref{tab:mechanisms}). At the same deviation from the target distribution, it accepts more draft tokens per verification round than Lenience and DIVERSED. This consistently improves the fidelity--acceptance trade-off for both model pairs.

\paragraph{Acceptance and speed.}
Table~\ref{tab:acceptance-speed} tests whether greater acceptance accelerates actual LlamaGen B$\to$L generation by sweeping interpolation strength. From $s=0$ to $s=8$, accepted length increases from 2.17 to 3.97 draft tokens per round, while round time stays at 9.65--9.95\,ms. Throughput rises from 329 to 500 token/s, confirming acceleration through greater acceptance at nearly constant per-round cost.

\begin{table}[!ht]
\centering
\caption{Strength sweep on LlamaGen B$\to$L. Higher acceptance increases throughput while per-round time remains nearly constant.}
\label{tab:acceptance-speed}
\small
\setlength{\tabcolsep}{3pt}
\begin{tabular}{@{}cccc@{}}
\toprule
$s$ & Accepted length $\uparrow$ & Time/round (ms) $\downarrow$ & TPS $\uparrow$ \\
\midrule
0.0 & 2.17 & 9.65 & 328.9 \\
0.5 & 2.68 & 9.82 & 374.7 \\
1.0 & 3.07 & 9.84 & 413.5 \\
2.0 & 3.66 & 9.92 & 470.0 \\
3.0 & 3.88 & 9.95 & 490.8 \\
4.0 & 3.93 & 9.94 & 496.2 \\
8.0 & 3.97 & 9.92 & 500.5 \\
\bottomrule
\end{tabular}
\end{table}

\section{Conclusion}
\label{sec:conclusion}
SpecInterp expands model family capability surfaces through training-free distribution interpolation between frozen models. A clipped fidelity--acceptance objective determines the node law, and recursive speculative verification preserves that law across candidate rejections. Experiments on LlamaGen and FlexAR map these capability surfaces across model pairs and interpolation strengths. Pairwise comparisons quantify this expansion through speed--quality coverage area, where SpecInterp achieves the largest measured values under the shared evaluation window for each task. The family-level frontiers and pair-contribution analysis show how different model pairs contribute to the expanded capability surfaces under different inference latency budgets.

\label{sec:main_end}
\clearpage
\flushbottom
{\small
\nocite{dao2022flashattention,kwon2023pagedattention}
\nocite{chen2026quotaaccept,chen2026schemafill,chen2025hawk,chen2026resispec}
\bibliographystyle{ieeenat_fullname}
\bibliography{references}

\begin{thebibliography}{48}
\providecommand{\natexlab}[1]{#1}
\providecommand{\url}[1]{\texttt{#1}}
\expandafter\ifx\csname urlstyle\endcsname\relax
  \providecommand{\doi}[1]{doi: #1}\else
  \providecommand{\doi}{doi: \begingroup \urlstyle{rm}\Url}\fi

\bibitem[Boyd and Vandenberghe(2004)]{boyd2004convex}
Stephen Boyd and Lieven Vandenberghe.
\newblock \emph{Convex Optimization}.
\newblock Cambridge University Press, 2004.

\bibitem[Cai et~al.(2020)Cai, Gan, Wang, Zhang, and Han]{cai2020onceforall}
Han Cai, Chuang Gan, Tianzhe Wang, Zhekai Zhang, and Song Han.
\newblock Once-for-all: Train one network and specialize it for efficient
  deployment.
\newblock In \emph{International Conference on Learning Representations}, 2020.

\bibitem[Cai et~al.(2024)Cai, Li, Geng, Peng, Lee, Chen, and
  Dao]{cai2024medusa}
Tianle Cai, Yuhong Li, Zhengyang Geng, Hongwu Peng, Jason~D. Lee, Deming Chen,
  and Tri Dao.
\newblock {Medusa}: Simple {LLM} inference acceleration framework with multiple
  decoding heads.
\newblock In \emph{Proceedings of the 41st International Conference on Machine
  Learning}, pages 5209--5235, 2024.

\bibitem[Chen et~al.(2023)Chen, Borgeaud, Irving, Lespiau, Sifre, and
  Jumper]{chen2023accelerating}
Charlie Chen, Sebastian Borgeaud, Geoffrey Irving, Jean-Baptiste Lespiau,
  Laurent Sifre, and John Jumper.
\newblock Accelerating large language model decoding with speculative sampling.
\newblock \emph{arXiv preprint arXiv:2302.01318}, 2023.

\bibitem[Chen et~al.(2020)Chen, Radford, Child, Wu, Jun, Luan, and
  Sutskever]{chen2020pixels}
Mark Chen, Alec Radford, Rewon Child, Jeffrey Wu, Heewoo Jun, David Luan, and
  Ilya Sutskever.
\newblock Generative pretraining from pixels.
\newblock In \emph{Proceedings of the 37th International Conference on Machine
  Learning}, 2020.

\bibitem[Chen et~al.(2025)Chen, Jiang, Ye, and Zhan]{chen2025hawk}
Zhi-Kai Chen, Jun-Peng Jiang, Han-Jia Ye, and De-Chuan Zhan.
\newblock {Hawk}: Leveraging spatial context for faster autoregressive
  text-to-image generation.
\newblock \emph{arXiv preprint arXiv:2510.25739}, 2025.

\bibitem[Chen et~al.(2026{\natexlab{a}})Chen, Ding, Guo, Zhan, and
  Ye]{chen2026quotaaccept}
Zhi-Kai Chen, Mo-Han Ding, Wen-Hao Guo, De-Chuan Zhan, and Han-Jia Ye.
\newblock {QuotaAccept}: Exact and optimal sequential verification for
  multi-candidate speculative decoding.
\newblock \emph{arXiv preprint arXiv:2612.31275}, 2026{\natexlab{a}}.

\bibitem[Chen et~al.(2026{\natexlab{b}})Chen, Li, Zhan, and
  Ye]{chen2026schemafill}
Zhi-Kai Chen, Song-Yan Li, De-Chuan Zhan, and Han-Jia Ye.
\newblock {SchemaFill}: Efficient {LLM} tool calling via slot-parallel
  speculative decoding.
\newblock \emph{arXiv preprint arXiv:2610.07086}, 2026{\natexlab{b}}.

\bibitem[Chen et~al.(2026{\natexlab{c}})Chen, Tao, Mao, Zhan, and
  Ye]{chen2026resispec}
Zhi-Kai Chen, Jun-Jie Tao, Wei-Xiang Mao, De-Chuan Zhan, and Han-Jia Ye.
\newblock {ResiSpec}: Enhancing multi-candidate speculative sampling via
  residual distribution shaping.
\newblock \emph{arXiv preprint arXiv:2608.24411}, 2026{\natexlab{c}}.

\bibitem[Chong and Forsyth(2020)]{chong2020unbiased}
Min~Jin Chong and David Forsyth.
\newblock Effectively unbiased {FID} and inception score and where to find
  them.
\newblock In \emph{Proceedings of the IEEE/CVF Conference on Computer Vision
  and Pattern Recognition}, 2020.

\bibitem[Cover and Thomas(2006)]{cover2006information}
Thomas~M. Cover and Joy~A. Thomas.
\newblock \emph{Elements of Information Theory}.
\newblock John Wiley \& Sons, 2nd edition, 2006.

\bibitem[Dao et~al.(2022)Dao, Fu, Ermon, Rudra, and
  R{\'e}]{dao2022flashattention}
Tri Dao, Dan Fu, Stefano Ermon, Atri Rudra, and Christopher R{\'e}.
\newblock {FlashAttention}: Fast and memory-efficient exact attention with
  {IO}-awareness.
\newblock In \emph{Advances in Neural Information Processing Systems}, 2022.

\bibitem[Esser et~al.(2021)Esser, Rombach, and Ommer]{esser2021taming}
Patrick Esser, Robin Rombach, and Bj{\"o}rn Ommer.
\newblock Taming transformers for high-resolution image synthesis.
\newblock In \emph{Proceedings of the IEEE/CVF Conference on Computer Vision
  and Pattern Recognition}, 2021.

\bibitem[Gao et~al.(2026)Gao, Rezaei, Cy, Ye, Jovanovi{\'c}, Allardice,
  Dehghan, Zamir, Bachmann, and Kar]{gao2026ordered}
Zhitong Gao, Parham Rezaei, Ali Cy, Mingqiao Ye, Nata{\v{s}}a Jovanovi{\'c},
  Jesse Allardice, Afshin Dehghan, Amir Zamir, Roman Bachmann, and
  O{\u{g}}uzhan~Fatih Kar.
\newblock ({1D}) ordered tokens enable efficient test-time search.
\newblock \emph{arXiv preprint arXiv:2604.15453}, 2026.

\bibitem[Ghosh et~al.(2023)Ghosh, Hajishirzi, and Schmidt]{ghosh2023geneval}
Dhruba Ghosh, Hannaneh Hajishirzi, and Ludwig Schmidt.
\newblock {GenEval}: An object-focused framework for evaluating text-to-image
  alignment.
\newblock In \emph{Advances in Neural Information Processing Systems}, 2023.

\bibitem[Hao and Mou(2026)]{hao2026cactus}
Yongchang Hao and Lili Mou.
\newblock {Cactus}: Accelerating auto-regressive decoding with constrained
  acceptance speculative sampling.
\newblock In \emph{International Conference on Learning Representations}, 2026.

\bibitem[Heusel et~al.(2017)Heusel, Ramsauer, Unterthiner, Nessler, and
  Hochreiter]{heusel2017gans}
Martin Heusel, Hubert Ramsauer, Thomas Unterthiner, Bernhard Nessler, and Sepp
  Hochreiter.
\newblock {GANs} trained by a two time-scale update rule converge to a local
  {Nash} equilibrium.
\newblock In \emph{Advances in Neural Information Processing Systems}, 2017.

\bibitem[Hinton et~al.(2015)Hinton, Vinyals, and Dean]{hinton2015distilling}
Geoffrey Hinton, Oriol Vinyals, and Jeff Dean.
\newblock Distilling the knowledge in a neural network.
\newblock \emph{arXiv preprint arXiv:1503.02531}, 2015.

\bibitem[Ho and Salimans(2022)]{ho2022classifierfree}
Jonathan Ho and Tim Salimans.
\newblock Classifier-free diffusion guidance.
\newblock \emph{arXiv preprint arXiv:2207.12598}, 2022.

\bibitem[Ishibuchi et~al.(2017)Ishibuchi, Imada, Setoguchi, and
  Nojima]{ishibuchi2017reference}
Hisao Ishibuchi, Ryo Imada, Yu Setoguchi, and Yusuke Nojima.
\newblock Reference point specification in hypervolume calculation for fair
  comparison and efficient search.
\newblock In \emph{Proceedings of the Genetic and Evolutionary Computation
  Conference}, pages 585--592. Association for Computing Machinery, 2017.

\bibitem[Jang et~al.(2025)Jang, Park, Yang, Jung, Yun, Kundu, Kim, and
  Yang]{jang2025lantern}
Doohyuk Jang, Sihwan Park, June~Yong Yang, Yeonsung Jung, Jihun Yun, Souvik
  Kundu, Sung-Yub Kim, and Eunho Yang.
\newblock {LANTERN}: Accelerating visual autoregressive models with relaxed
  speculative decoding.
\newblock In \emph{International Conference on Learning Representations}, 2025.

\bibitem[Kangaslahti and Alvarez-Melis(2025)]{kangaslahti2025interpolation}
Sara Kangaslahti and David Alvarez-Melis.
\newblock Continuous language model interpolation yields dynamic and
  controllable text generation.
\newblock \emph{Transactions on Machine Learning Research}, 2025.

\bibitem[Kangaslahti et~al.(2026)Kangaslahti, Nayak, Geuter, Fumero, Locatello,
  and Alvarez-Melis]{kangaslahti2026boomerang}
Sara Kangaslahti, Nihal~V. Nayak, Jonathan Geuter, Marco Fumero, Francesco
  Locatello, and David Alvarez-Melis.
\newblock Boomerang distillation enables zero-shot model size interpolation.
\newblock In \emph{International Conference on Learning Representations}, 2026.

\bibitem[Kwon et~al.(2023)Kwon, Li, Zhuang, Sheng, Zheng, Yu, Gonzalez, Zhang,
  and Stoica]{kwon2023pagedattention}
Woosuk Kwon, Zhuohan Li, Siyuan Zhuang, Ying Sheng, Lianmin Zheng, Cody~Hao Yu,
  Joseph~E. Gonzalez, Hao Zhang, and Ion Stoica.
\newblock Efficient memory management for large language model serving with
  {PagedAttention}.
\newblock In \emph{Proceedings of the 29th Symposium on Operating Systems
  Principles}, 2023.

\bibitem[Kynk{\"a}{\"a}nniemi et~al.(2019)Kynk{\"a}{\"a}nniemi, Karras, Laine,
  Lehtinen, and Aila]{kynkaanniemi2019improved}
Tuomas Kynk{\"a}{\"a}nniemi, Tero Karras, Samuli Laine, Jaakko Lehtinen, and
  Timo Aila.
\newblock Improved precision and recall metric for assessing generative models.
\newblock In \emph{Advances in Neural Information Processing Systems}, 2019.

\bibitem[Leviathan et~al.(2023)Leviathan, Kalman, and
  Matias]{leviathan2023fast}
Yaniv Leviathan, Matan Kalman, and Yossi Matias.
\newblock Fast inference from transformers via speculative decoding.
\newblock In \emph{Proceedings of the 40th International Conference on Machine
  Learning}, pages 19274--19286. PMLR, 2023.

\bibitem[Li et~al.(2026)Li, Zhang, Du, and Ji]{li2026annealed}
Xingyao Li, Fengzhuo Zhang, Cunxiao Du, and Hui Ji.
\newblock Annealed relaxation of speculative decoding for faster autoregressive
  image generation.
\newblock \emph{Proceedings of the AAAI Conference on Artificial Intelligence},
  40\penalty0 (28):\penalty0 23212--23220, 2026.

\bibitem[Li et~al.(2024)Li, Wei, Zhang, and Zhang]{li2024eagle}
Yuhui Li, Fangyun Wei, Chao Zhang, and Hongyang Zhang.
\newblock {EAGLE}: Speculative sampling requires rethinking feature
  uncertainty.
\newblock In \emph{Proceedings of the 41st International Conference on Machine
  Learning}, pages 28935--28948, 2024.

\bibitem[Miao et~al.(2024)Miao, Oliaro, Zhang, Cheng, Wang, Zhang, Wong, Zhu,
  Yang, Shi, Shi, Chen, Arfeen, Abhyankar, and Jia]{miao2024specinfer}
Xupeng Miao, Gabriele Oliaro, Zhihao Zhang, Xinhao Cheng, Zeyu Wang, Zhengxin
  Zhang, Rae Ying~Yee Wong, Alan Zhu, Lijie Yang, Xiaoxiang Shi, Chunan Shi,
  Zhuoming Chen, Daiyaan Arfeen, Reyna Abhyankar, and Zhihao Jia.
\newblock {SpecInfer}: Accelerating large language model serving with
  tree-based speculative inference and verification.
\newblock In \emph{Proceedings of the 29th ACM International Conference on
  Architectural Support for Programming Languages and Operating Systems, Volume
  3}. Association for Computing Machinery, 2024.

\bibitem[Narasimhan et~al.(2025)Narasimhan, Jitkrittum, Rawat, Kim, Gupta,
  Menon, and Kumar]{narasimhan2025cascades}
Harikrishna Narasimhan, Wittawat Jitkrittum, Ankit~Singh Rawat, Seungyeon Kim,
  Neha Gupta, Aditya~Krishna Menon, and Sanjiv Kumar.
\newblock Faster cascades via speculative decoding.
\newblock In \emph{International Conference on Learning Representations}, 2025.

\bibitem[Park et~al.(2025)Park, Jang, Kim, Kundu, and Yang]{park2025lanternpp}
Sihwan Park, Doohyuk Jang, Sungyub Kim, Souvik Kundu, and Eunho Yang.
\newblock {LANTERN++}: Enhancing relaxed speculative decoding with static tree
  drafting for visual auto-regressive models.
\newblock \emph{arXiv preprint arXiv:2502.06352}, 2025.

\bibitem[Parmar et~al.(2022)Parmar, Zhang, and Zhu]{parmar2022aliased}
Gaurav Parmar, Richard Zhang, and Jun-Yan Zhu.
\newblock On aliased resizing and surprising subtleties in {GAN} evaluation.
\newblock In \emph{Proceedings of the IEEE/CVF Conference on Computer Vision
  and Pattern Recognition}, pages 11410--11420, 2022.

\bibitem[Ramesh et~al.(2021)Ramesh, Pavlov, Goh, Gray, Voss, Radford, Chen, and
  Sutskever]{ramesh2021zeroshot}
Aditya Ramesh, Mikhail Pavlov, Gabriel Goh, Scott Gray, Chelsea Voss, Alec
  Radford, Mark Chen, and Ilya Sutskever.
\newblock Zero-shot text-to-image generation.
\newblock In \emph{Proceedings of the 38th International Conference on Machine
  Learning}, 2021.

\bibitem[Russakovsky et~al.(2015)Russakovsky, Deng, Su, Krause, Satheesh, Ma,
  Huang, Karpathy, Khosla, Bernstein, Berg, and
  Fei-Fei]{russakovsky2015imagenet}
Olga Russakovsky, Jia Deng, Hao Su, Jonathan Krause, Sanjeev Satheesh, Sean Ma,
  Zhiheng Huang, Andrej Karpathy, Aditya Khosla, Michael Bernstein,
  Alexander~C. Berg, and Li Fei-Fei.
\newblock {ImageNet} large scale visual recognition challenge.
\newblock \emph{International Journal of Computer Vision}, 115:\penalty0
  211--252, 2015.

\bibitem[So et~al.(2025)So, Shin, Kook, and Park]{so2025grouped}
Junhyuk So, Juncheol Shin, Hyunho Kook, and Eunhyeok Park.
\newblock Grouped speculative decoding for autoregressive image generation.
\newblock In \emph{Proceedings of the IEEE/CVF International Conference on
  Computer Vision}, pages 15375--15384, 2025.

\bibitem[Stern et~al.(2018)Stern, Shazeer, and Uszkoreit]{stern2018blockwise}
Mitchell Stern, Noam Shazeer, and Jakob Uszkoreit.
\newblock Blockwise parallel decoding for deep autoregressive models.
\newblock In \emph{Advances in Neural Information Processing Systems}, 2018.

\bibitem[Sun et~al.(2024)Sun, Jiang, Chen, Zhang, Peng, Luo, and
  Yuan]{sun2024llamagen}
Peize Sun, Yi Jiang, Shoufa Chen, Shilong Zhang, Bingyue Peng, Ping Luo, and
  Zehuan Yuan.
\newblock Autoregressive model beats diffusion: {Llama} for scalable image
  generation.
\newblock \emph{arXiv preprint arXiv:2406.06525}, 2024.

\bibitem[Teng et~al.(2025)Teng, Shi, Liu, Ning, Dai, Wang, Li, and
  Liu]{teng2025sjd}
Yao Teng, Han Shi, Xian Liu, Xuefei Ning, Guohao Dai, Yu Wang, Zhenguo Li, and
  Xihui Liu.
\newblock Accelerating auto-regressive text-to-image generation with
  training-free speculative {Jacobi} decoding.
\newblock In \emph{International Conference on Learning Representations}, 2025.

\bibitem[Tian et~al.(2024)Tian, Jiang, Yuan, Peng, and Wang]{tian2024var}
Keyu Tian, Yi Jiang, Zehuan Yuan, Bingyue Peng, and Liwei Wang.
\newblock Visual autoregressive modeling: Scalable image generation via
  next-scale prediction.
\newblock In \emph{Advances in Neural Information Processing Systems}, 2024.

\bibitem[van~den Oord et~al.(2017)van~den Oord, Vinyals, and
  Kavukcuoglu]{oord2017neural}
Aaron van~den Oord, Oriol Vinyals, and Koray Kavukcuoglu.
\newblock Neural discrete representation learning.
\newblock In \emph{Advances in Neural Information Processing Systems}, 2017.

\bibitem[Vaswani et~al.(2017)Vaswani, Shazeer, Parmar, Uszkoreit, Jones, Gomez,
  Kaiser, and Polosukhin]{vaswani2017attention}
Ashish Vaswani, Noam Shazeer, Niki Parmar, Jakob Uszkoreit, Llion Jones,
  Aidan~N. Gomez, {\L}ukasz Kaiser, and Illia Polosukhin.
\newblock Attention is all you need.
\newblock In \emph{Advances in Neural Information Processing Systems}, 2017.

\bibitem[Wang et~al.(2026)Wang, Kasa, S, Kasa, Zou, Negi, Zhang, Jiang, and
  Song]{wang2026diversed}
Ziyi Wang, Siva~Rajesh Kasa, Ankith~M S, Santhosh~Kumar Kasa, Jiaru Zou, Sumit
  Negi, Ruqi Zhang, Nan Jiang, and Qifan Song.
\newblock {DIVERSED}: Relaxed speculative decoding via dynamic ensemble
  verification.
\newblock In \emph{Proceedings of the 29th International Conference on
  Artificial Intelligence and Statistics}, pages 2341--2349. PMLR, 2026.

\bibitem[Wortsman et~al.(2022{\natexlab{a}})Wortsman, Ilharco, Gadre, Roelofs,
  Gontijo-Lopes, Morcos, Namkoong, Farhadi, Carmon, Kornblith, and
  Schmidt]{wortsman2022soups}
Mitchell Wortsman, Gabriel Ilharco, Samir~Ya Gadre, Rebecca Roelofs, Raphael
  Gontijo-Lopes, Ari~S Morcos, Hongseok Namkoong, Ali Farhadi, Yair Carmon,
  Simon Kornblith, and Ludwig Schmidt.
\newblock Model soups: averaging weights of multiple fine-tuned models improves
  accuracy without increasing inference time.
\newblock In \emph{Proceedings of the 39th International Conference on Machine
  Learning}, 2022{\natexlab{a}}.

\bibitem[Wortsman et~al.(2022{\natexlab{b}})Wortsman, Ilharco, Kim, Li,
  Kornblith, Roelofs, Lopes, Hajishirzi, Farhadi, Namkoong, and
  Schmidt]{wortsman2022robust}
Mitchell Wortsman, Gabriel Ilharco, Jong~Wook Kim, Mike Li, Simon Kornblith,
  Rebecca Roelofs, Raphael~Gontijo Lopes, Hannaneh Hajishirzi, Ali Farhadi,
  Hongseok Namkoong, and Ludwig Schmidt.
\newblock Robust fine-tuning of zero-shot models.
\newblock In \emph{Proceedings of the IEEE/CVF Conference on Computer Vision
  and Pattern Recognition}, 2022{\natexlab{b}}.

\bibitem[Xia et~al.(2024)Xia, Yang, Dong, Wang, Li, Ge, Liu, Li, and
  Sui]{xia2024survey}
Heming Xia, Zhe Yang, Qingxiu Dong, Peiyi Wang, Yongqi Li, Tao Ge, Tianyu Liu,
  Wenjie Li, and Zhifang Sui.
\newblock Unlocking efficiency in large language model inference: A
  comprehensive survey of speculative decoding.
\newblock In \emph{Findings of the Association for Computational Linguistics:
  ACL 2024}, pages 7655--7671, 2024.

\bibitem[Yu et~al.(2019)Yu, Yang, Xu, Yang, and Huang]{yu2019slimmable}
Jiahui Yu, Linjie Yang, Ning Xu, Jianchao Yang, and Thomas Huang.
\newblock Slimmable neural networks.
\newblock In \emph{International Conference on Learning Representations}, 2019.

\bibitem[Yu et~al.(2025)Yu, He, Deng, Shen, and Chen]{yu2025rar}
Qihang Yu, Ju He, Xueqing Deng, Xiaohui Shen, and Liang-Chieh Chen.
\newblock Randomized autoregressive visual generation.
\newblock In \emph{Proceedings of the IEEE/CVF International Conference on
  Computer Vision}, 2025.

\bibitem[Zitzler et~al.(2007)Zitzler, Brockhoff, and
  Thiele]{zitzler2007hypervolume}
Eckart Zitzler, Dimo Brockhoff, and Lothar Thiele.
\newblock The hypervolume indicator revisited: On the design of
  {Pareto}-compliant indicators via weighted integration.
\newblock In \emph{Evolutionary Multi-Criterion Optimization}, pages 862--876.
  Springer, 2007.

\end{thebibliography}
}
\clearpage
\appendix
\section{Distribution construction and sampling details}
\label{app:proofs}

We give the derivation and sampling conditions for the construction in Section~\ref{sec:method}, together with the distributional consistency proof for standard speculative sampling in Section~\ref{subsec:sampling}. Throughout, $\cV$ is finite, $p,q$ are probability vectors, $S_p=\{y:p(y)>0\}$, and $\Delta_p$ is the probability simplex supported on $S_p$. We use natural logarithms and $0\log0=0$.
For $M\in\Delta_p$, the target-relative divergence is
\begin{equation}
 \KL(M\Vert p)=\sum_{y:M(y)>0}M(y)\log\frac{M(y)}{p(y)}.
 \label{eq:target-kl}
\end{equation}

\subsection{Clipped-solution derivation}
\label{app:clip}

We prove Proposition~\ref{prop:clipped-optimum}.
The objective in Equation~\ref{eq:tilt-objective} is continuous on the compact set $\Delta_p$, so a minimizer exists. The KL term is strictly convex there and TV is convex, giving uniqueness. For finite $s$, the minimizer has positive mass on each coordinate in $S_p$. Indeed, adding mass $\epsilon$ to a zero coordinate while removing it from a positive coordinate contributes $\epsilon\log\epsilon+O(\epsilon)$ to the objective change; the bounded TV change is $O(\epsilon)$. This perturbation decreases the objective for sufficiently small $\epsilon$.

Using Equation~\ref{eq:acceptance}, we can omit a constant and minimize
\begin{equation}
 \sum_{y\in S_p}M(y)\log\frac{M(y)}{p(y)}
 -s\sum_{y\in S_p}\min\{M(y),q(y)\}.
 \label{eq:equivalent-objective}
\end{equation}
Let $\nu_y$ be a supergradient of $\min\{M(y),q(y)\}$ with respect to $M(y)$. It equals $1$ for $M(y)<q(y)$, $0$ for $M(y)>q(y)$, and lies in $[0,1]$ at equality. Stationarity with multiplier $\lambda$ for normalization gives
\begin{equation}
 \log\frac{M(y)}{p(y)}+1-s\nu_y+\lambda=0.
 \label{eq:stationarity}
\end{equation}
Set $A=\exp(-1-\lambda)$. If $M(y)>q(y)$, stationarity gives $M(y)=Ap(y)$ and $q(y)/p(y)<A$. If $M(y)<q(y)$, it gives $M(y)=Ae^sp(y)$ and $q(y)/p(y)>Ae^s$. At equality, a valid $\nu_y$ exists precisely when $A\leq q(y)/p(y)\leq Ae^s$. Together these cases yield Equation~\ref{eq:clipped-target}. The convex optimality conditions are sufficient~\cite{boyd2004convex}, giving the stated solution.

To find a normalizer, write $r_y=q(y)/p(y)$ on $S_p$ and define
\begin{equation}
 g(A)=\sum_{y\in S_p}p(y)\clip(r_y,A,Ae^s).
 \label{eq:normalization}
\end{equation}
This function is continuous and nondecreasing. At $A=e^{-s}$, each clipped ratio is at most one, giving $g(e^{-s})\leq1$; at $A=1$, each is at least one, giving $g(1)\geq1$. A normalizing root therefore exists in $[e^{-s},1]$. Multiple roots on a flat interval give the same probability vector by uniqueness of the minimizer. At $s=0$, $A=1$ and $M_0=p$.

\subsection{Local trade-off properties}
\label{app:monotonicity}
We prove the monotonicity and Pareto statements of Proposition~\ref{prop:local-control}. Fix $p,q$ and choose $0\leq s_1<s_2<\infty$. Let $D_i=\KL(M_{s_i}\Vert p)$ and $T_i=\TV(M_{s_i},q)$. Optimality gives
\begin{align}
 D_1+s_1T_1&\leq D_2+s_1T_2,\label{eq:optimality-s1}\\
 D_2+s_2T_2&\leq D_1+s_2T_1.\label{eq:optimality-s2}
\end{align}
Adding these inequalities yields $T_2\leq T_1$, and rearranging gives
\begin{equation}
 s_1(T_1-T_2)\leq D_2-D_1\leq s_2(T_1-T_2).
 \label{eq:tradeoff-bounds}
\end{equation}
Hence both acceptance $1-T_i$ and divergence $D_i$ are nondecreasing. For positive $s$, a feasible distribution improving either objective without worsening the other would strictly reduce the weighted objective. The solution therefore lies on the local fidelity--acceptance frontier. Taking a constraint equal to its attained value gives the corresponding constrained optimum. Plateaus can make the mapping from a constraint value to $s$ nonunique. These comparisons hold for fixed node laws; changing $s$ in generation changes the visited prefixes as well.

\subsection{Local fidelity bound}
\label{app:kl-bound}
We complete Proposition~\ref{prop:local-control} by proving Equation~\ref{eq:local-kl-bound}. At $s=0$, $M_0=p$ and the bound is zero. For $s>0$, let $r(y)=M_s(y)/p(y)$ on $S_p$. Proposition~\ref{prop:clipped-optimum} gives $r\in[a,b]$ with $a=A$, $b=Ae^s$, and $\mathbb E_p[r]=1$.

\paragraph{Sharp bound from the ratio interval.}
Convexity places $r\log r$ below its secant through $a,b$. Taking expectation and using $\mathbb E_p[r]=1$ yields
\begin{equation}
 \begin{split}
 \KL(M_s\Vert p)
 &\leq\frac{(b-1)a\log a+(1-a)b\log b}{b-a}\\
 &=\log a+c_s(1-a),
 \end{split}
 \label{eq:kl-secant-bound}
\end{equation}
where $c_s=s/(1-e^{-s})$. The right-hand side is concave in $a$ and maximized at $a=1/c_s$. The inequalities $1-e^{-s}\leq s\leq e^s-1$ give $1\leq c_s\leq e^s$, so this maximizer lies in $[e^{-s},1]$. Substitution gives $\kappa(s)=c_s-1-\log c_s$. The bound is attained among normalized density ratios with log-span $s$: take $r$ supported on $a=1/c_s$ and $b=e^s/c_s$, with $p$-probabilities $(b-1)/(b-a)$ and $(1-a)/(b-a)$. These probabilities are nonnegative, sum to one, and give $\mathbb E_p[r]=1$.

\paragraph{Linear and quadratic bounds.}
For any such normalized ratio, $a\leq1\leq b$ and $b\leq e^s$, so $\mathbb E_{M_s}[\log r]\leq s$. To obtain the quadratic bound, set $Z=\log r$ and $F(t)=\log\mathbb E_p[e^{tZ}]$ for $0\leq t\leq1$. Finite support and $a>0$ allow differentiation. Since $F(0)=F(1)=0$, $F'(1)=\KL(M_s\Vert p)$ and
\begin{equation}
 \begin{split}
 F'(1)&=\int_0^1 tF''(t)\,dt\\
 &=\int_0^1 t\,\operatorname{Var}_{p_t}(Z)\,dt
 \leq\frac{s^2}{8},
 \end{split}
 \label{eq:kl-variance-bound}
\end{equation}
where $p_t(y)=p(y)e^{tZ(y)-F(t)}$. Indeed, $Z$ lies in an interval of width $s$; its squared distance from the interval midpoint is at most $s^2/4$, which also bounds its variance under any $p_t$. Applying both bounds to the two-point extremizer above gives $\kappa(s)\leq\min\{s,s^2/8\}$. This also implies $\kappa(s)\to0$ as $s\to0$. The proof uses only the normalized ratio interval, so zeros of $q$ and mass of $q$ outside $S_p$ do not affect the result.

\subsection{Fixed-target sampling}
\label{app:verification}
We prove Lemma~\ref{lem:acceptance} and the node-exactness part of Proposition~\ref{prop:sequence-control}.
For any fixed output law $R$ and candidate $x\sim q$, standard acceptance copies $x$ with probability $\min\{1,R(x)/q(x)\}$. Only sampled coordinates require this ratio, so $q(x)>0$. The mass of accepting token $y$ is $\min\{q(y),R(y)\}$. The rejection probability is
\begin{equation}
 \begin{split}
 Z&=1-\sum_y\min\{q(y),R(y)\}\\
 &=\sum_y(R(y)-q(y))_+.
 \end{split}
 \label{eq:rejection-mass}
\end{equation}
When $Z>0$, an independent draw from $(R-q)_+/Z$ contributes the remaining mass $(R(y)-q(y))_+$. Adding the two branches gives $R(y)$ coordinatewise. When $Z=0$, $R=q$ and every proposal is accepted. This is the standard speculative sampling identity~\cite{leviathan2023fast,chen2023accelerating}.

For a single proposal, the mass copied at $y$ is bounded by both $q(y)$ and $R(y)$. Thus the maximum total acceptance probability is $\sum_y\min\{q(y),R(y)\}$, which the rule attains. This establishes the efficiency proxy in Equation~\ref{eq:acceptance}.

Now take $K$ iid proposals from the same $q$, with a value-independent inspection order, and set $R_1=M_s$. The uninspected next proposal still has law $q$ after previous rejections. Conditional on a rejection at stage $j$, use the subsequent stages to sample from $R_{j+1}=(R_j-q)_+/Z_j$. At the final stage, fallback samples $R_{K+1}$ directly. Backward induction using the one-step identity shows that the remaining procedure at stage $j$ emits $R_j$, and consequently the full node emits $M_s$. Acceptance and fallback draws use randomness independent of the proposals. A zero residual has zero probability of being reached through rejection and needs no normalization.

\subsection{Distributional consistency of speculative sampling}
\label{app:spec-consistency}

\begin{proposition}[Target-distribution preservation]
\label{prop:spec-consistency}
For the sampler in Section~\ref{subsec:sampling}, assume exact arithmetic, causal target evaluation matching sequential evaluation, and fresh independent randomness for proposal, verification, and correction draws. Choose each positive finite block length before drafting, verify in order without consulting later candidates, and restart from the committed prefix. Then the first $N$ outputs have distribution
\begin{equation}
 \Pr(X_{1:N}=x_{1:N}\mid c)
 =\prod_{t=1}^{N}p_t(x_t\mid x_{<t},c).
 \label{eq:spec-sequence-consistency}
\end{equation}
\end{proposition}

\begin{proof}
At a fixed prefix, acceptance contributes mass $\min\{q(y),p(y)\}$ and residual correction contributes $(p(y)-q(y))_+$, summing to $p(y)$ by Appendix~\ref{app:verification}. A zero residual implies certain acceptance; coordinates with $q(y)=0$ are handled by correction.

Reveal each draft token only when verification reaches it. Earlier decisions do not inspect later candidates, so its conditional law remains $q_t$. All preceding tokens in the block have been accepted, making its prefix the committed prefix; causal evaluation supplies the corresponding $p_t$. The one-step identity therefore gives the target law for the next output. Rejection discards the unused suffix and restarts, while full acceptance adds a direct target draw, preserving this property across rounds. Averaging over revealed histories with the same output prefix gives $\Pr(X_t=y\mid X_{<t},c)=p_t(y\mid X_{<t},c)$. Each round advances, so truncation at $N$ is well-defined; the chain rule proves the claim.
\end{proof}

\subsection{Tree composition}
\label{app:history}
For Proposition~\ref{prop:sequence-control}, fix a condition $c$, finite output length $N$, finite strength $s$, and finite tree settings. Work in exact arithmetic. At each reached parent $u$, reveal its candidates only as they are inspected. The available history contains the committed prefix and previously revealed sampling outcomes, but not the current parent's uninspected candidates or their descendants. The tree sampler satisfies the following conditions:
\begin{enumerate}
 \item $p_u$ and $q_u$ correspond to the actual prefix at $u$. Ancestor-only tree evaluation agrees with sequential model evaluation, and cache updates condition both models on exactly the committed tokens, including each closing residual or leaf draw.
 \item Conditional on the information used to reach $u$, its children are iid draws from $q_u$. Their inspection order is independent of their values; duplicate draws are retained.
 \item $M_{s,u}$ is determined by $p_u,q_u,s$ before inspecting those children. Verification decisions do not use uninspected descendants, and acceptance/fallback random numbers are independent of proposal draws.
\end{enumerate}
Under these conditions, the node argument in Appendix~\ref{app:verification} applies at each reached parent. Accepted proposals select a branch; final-residual draws end traversal. A leaf uses a sample from $p_u$ and also ends traversal. The next round updates both model caches with the committed tokens before drafting again.

For positive $s$, this defines a stateful policy with tilted transitions at internal nodes and target transitions at leaves. For $s=0$, both internal and leaf transitions have the target conditional law $p_u$, so repeated conditioning gives the target sequence distribution. Direct top-$k$ selection, deduplication, or value-dependent sibling sorting changes the proposal process and is outside the iid condition used here.

\subsection{Sequence-level fidelity bound}
\label{app:sequence-bound}
We prove Equation~\ref{eq:sequence-kl-bound} under the conditions of Appendix~\ref{app:history}. Let $H_t$ be the revealed execution history immediately before the parent-level procedure that emits token $X_t$, before inspecting that parent's candidates. It includes $X_{<t}$ and whether the step is internal or a leaf. Let $I_t$ be the indicator of an internal step and $T=\sum_{t=1}^N I_t$. An internal step includes any final-residual correction after all its siblings reject.

\paragraph{Conditional node law.}
Given $H_t$, the uninspected siblings have the stated iid proposal law. Appendix~\ref{app:verification} shows that their complete recursive procedure, including correction, emits $M_{s,t}$. A leaf emits $p_t$ directly. Thus the conditional output law $L_t(\cdot\mid H_t)$ satisfies
\begin{equation}
 \KL\!\left(L_t(\cdot\mid H_t)\Vert p_t\right)
 \leq I_t\kappa(s),
 \label{eq:history-kl-bound}
\end{equation}
by Proposition~\ref{prop:local-control}. Here $p_t=p_t(\cdot\mid X_{<t},c)$ is the same for all internal histories with that output prefix.

\paragraph{Marginalization and the chain rule.}
Let $\bar M_t(\cdot\mid X_{<t},c)$ be the actual next-token law after averaging over $H_t$. Convexity of KL in its first argument gives
\begin{equation}
 \begin{split}
 \KL(\bar M_t\Vert p_t)
 &\leq\mathbb E_s\!\left[\KL(L_t\Vert p_t)\mid X_{<t},c\right]\\
 &\leq\kappa(s)\,\mathbb E_s[I_t\mid X_{<t},c].
 \end{split}
 \label{eq:mixture-kl-bound}
\end{equation}
All output laws are supported on the corresponding target support, so $\mathbb P_s\ll\mathbb P_p$. Applying the KL chain rule~\cite{cover2006information} on the finite token space yields
\begin{equation}
 \begin{split}
 \KL(\mathbb P_s\Vert\mathbb P_p)
 &=\sum_{t=1}^N\mathbb E_s[\KL(\bar M_t\Vert p_t)]\\
 &\leq\kappa(s)\sum_{t=1}^N\mathbb E_s[I_t]\\
 &=\kappa(s)\mathbb E_s[T]\leq N\kappa(s).
 \end{split}
 \label{eq:chain-kl-bound}
\end{equation}
Every traversal emits at least one token; truncation at $N$ does not change preceding transitions. At $s=0$, $\kappa(0)=0$ implies equality of the sequence laws.

\subsection{Acceptance with several candidates}
\label{app:multi}
Lemma~\ref{lem:acceptance} concerns one candidate, while a tree parent may hold several. The next statement relates the two.

\begin{proposition}[Multi-candidate acceptance]
In the setting of Appendix~\ref{app:verification} with $K$ candidates and $R_1=M$, all candidates are rejected with probability $\prod_{j=1}^{K}Z_j$, where $Z_1=\TV(M,q)$. Hence the node acceptance $\beta_K(M)=1-\prod_{j=1}^{K}Z_j$ is nondecreasing in $K$, and $\beta_K(M)\geq\beta_1(M)$. For $K=2$,
\begin{equation}
 1-\beta_2(M)=\sum_y\bigl(M(y)-(1+\TV(M,q))\,q(y)\bigr)_+ .
 \label{eq:miss-two}
\end{equation}
\end{proposition}

\begin{proof}
Stage $j$ is reached exactly when the first $j-1$ candidates are rejected. The residuals $R_j$ depend only on $M$ and $q$, and candidate $j$ is independent of the earlier candidates and of the earlier acceptance randomness. Given that stage $j$ is reached, it is therefore rejected with probability $1-\sum_y\min\{q(y),R_j(y)\}=Z_j$ by Equation~\ref{eq:rejection-mass}, and the probabilities multiply. Moreover $Z_1=\sum_y(M(y)-q(y))_+=\TV(M,q)$. For $K=2$ and $Z_1>0$,
\begin{equation*}
 Z_1Z_2=\sum_y\bigl((M(y)-q(y))_+-Z_1q(y)\bigr)_+ ,
\end{equation*}
which equals the right-hand side of Equation~\ref{eq:miss-two} because both expressions vanish where $M(y)\leq q(y)$. If $Z_1=0$, both sides are zero.
\end{proof}

In the tree $(2,2,1,1)$, $\beta_1(M)$ is thus the exact node acceptance at single-candidate parents and the acceptance of the first candidate at two-candidate parents. Equation~\ref{eq:miss-two} shows that the second candidate acts as if the draft mass were inflated by the factor $1+\TV(M,q)$.

\subsection{Numerical implementation}
\label{app:numerics}
For finite $s$, $g$ in Equation~\ref{eq:normalization} is piecewise linear with breakpoints $r_y$ and $r_ye^{-s}$. Within a breakpoint interval, partition the support into
\begin{subequations}\label{eq:clipping-regions}
\begin{align}
 \mathcal L&=\{y:r_y<A\},\label{eq:lower-region}\\
 \mathcal C&=\{y:A\leq r_y\leq Ae^s\},\label{eq:central-region}\\
 \mathcal H&=\{y:r_y>Ae^s\}.\label{eq:upper-region}
\end{align}
\end{subequations}
Then
\begin{equation}
 g(A)=A\sum_{\mathcal L}p(y)+\sum_{\mathcal C}q(y)
       +Ae^s\sum_{\mathcal H}p(y).
 \label{eq:piecewise-normalizer}
\end{equation}
Sorting the breakpoints and accumulating these masses locates a root interval. A linear solve gives $A$ if the interval has positive slope; a flat interval at height one admits any point in it. This requires $O(|\cV|\log|\cV|)$ time and $O(|\cV|)$ working storage per node before batching.

\section{Evaluation configuration}
\label{app:evaluation}

\subsection{Evaluation settings}
\label{app:protocol}
Table~\ref{tab:protocol} summarizes the settings for the experiments in Section~\ref{sec:experiments}. SpecInterp uses frozen models. Latency measures token generation on an RTX~4090, excluding text encoding and image decoding; throughput is $v=N/L$ in token/s, where $N$ is the number of generated tokens per image and $L$ is mean generation latency in seconds per image.

\begin{table*}[t]
\centering
\caption{Evaluation configuration. Generated-sample counts apply to each quality point.}
\label{tab:protocol}
\small
\begin{tabular}{@{}p{0.20\textwidth}p{0.35\textwidth}p{0.35\textwidth}@{}}
\toprule
Field & LlamaGen / ImageNet & FlexAR / GenEval \\
\midrule
Condition and scales & Class labels; B, L, XL, XXL, 3B & Text prompts; 113M, 382M, 1B, 3B \\
Family pairing grid & 10 smaller-to-larger pairs & 6 smaller-to-larger pairs \\
Family strength grid & $s\in\{1,2,3,4,8\}$ & $s\in\{1,2,3,4,8\}$ \\
Pairwise comparison & B$\to$L & 113M$\to$3B \\
Tuning quota & 7 settings per lossy method; one lossless reference & 7 settings per lossy method; one lossless reference \\
Generated samples & 5,000: 5 per class over 1,000 classes & 2,212: 4 per prompt over 553 prompts \\
Token and image sizes & 576 tokens; $384\times384$ images, evaluated at $256\times256$ & 256 tokens; $256\times256$ images \\
AR guidance & CFG 1.5 & CFG 1.5 \\
Tree shape & $(2,2,1,1)$ & $(2,2,1,1)$ \\
\bottomrule
\end{tabular}
\end{table*}

\paragraph{Family-level evaluation.}
\label{app:family-measurements}
Figure~\ref{fig:coverage} connects measured points with linear segments, including each pair's AR endpoints. Table~\ref{tab:frontier-contribution} attributes only the solid nondominated segments, excluding dotted gaps, using Equation~\ref{eq:frontier-contribution}.

\paragraph{Selection under latency budgets.}
\label{app:budget-selection}
Let $L_{\mathrm{small}}$ and $L_{\mathrm{large}}$ denote the standalone models' mean generation latencies. For $\alpha\in\{0.50,0.75,1.00\}$, the shared pair-specific budgets are
\begin{equation}
 b_\alpha=(1-\alpha)L_{\mathrm{small}}+\alpha L_{\mathrm{large}}.
 \label{eq:latency-budgets}
\end{equation}

For each method and budget, Table~\ref{tab:main} reports the lowest FID for LlamaGen or highest GenEval Overall for FlexAR among its evaluated configurations within the latency cap. Quality ties are resolved by lower latency.

\paragraph{Distribution-design evaluation.}
For Table~\ref{tab:mechanisms}, all methods use shared recorded distributions and draft candidates from 36 images per model pair with a fixed verification tree. Each method's parameter is calibrated to four mean $\KL(M\Vert p)$ budgets from 0.10 to 0.25 nats. Accepted length is computed on these shared candidates, and throughput is estimated from the resulting acceptance and interpolated per-round timings.

\subsection{Baseline settings}
\label{app:baseline-settings}
The methods introduced in Section~\ref{subsec:setup} share model pairs and tree execution, with equal parameter-sweep budgets.

Lenience and Cactus apply their acceptance tests to the residuals $R_j$ of Equation~\ref{eq:verification}, starting from $R_1=p$.
Lenience accepts candidate $x_j$ with probability $\min\{1,R_j(x_j)/(\ell\,q(x_j))\}$.
Cactus accepts it with probability $\min\{1,\gamma_j(x_j)/q(x_j)\}$, where $\gamma_j=\min\{R_j+\sqrt{2\delta R_j(1-R_j)},1\}$ pointwise, and draws from its own residual after the last rejection.
With one candidate, both reduce to the published rules; the multi-candidate forms are our adaptations.
Our static variant of DIVERSED replaces the trained mixing head with the scalar parameter $\alpha$ in $M_\alpha=(1-\alpha)p+\alpha q$. We hold $\alpha$ fixed within each configuration and sweep it across configurations to evaluate different interpolation strengths.
The Speculative Cascades difference rule selects $p$ if $\max_y q(y)<\max_y p(y)-\theta$ and $q$ otherwise.
Recursive rejection sampling realizes the selected DIVERSED or Cascades node law exactly.

\subsection{Quantifying capability surface expansion}
\label{app:area}
For the pairs in Table~\ref{tab:protocol}, quality $Q$ is recall for LlamaGen and GenEval Overall for FlexAR, both expressed as fractions. Speed $v$ is token-generation throughput in token/s.

We apply Equation~\ref{eq:area} within the evaluation window used in Table~\ref{tab:area} for each task: $[300,550]\times[0.65,0.75]$ for LlamaGen and $[120,260]\times[0.32,0.44]$ for FlexAR. Coordinates are throughput in token/s and quality as a fraction. Each task uses this single window for all methods. The bounds were chosen retrospectively. For bounds $v_-<v_+$ and $Q_-<Q_+$, define $c(t)=\min\{1,\max\{0,t\}\}$ and
\begin{subequations}\label{eq:area-normalization}
\begin{align}
 \tilde v_a&=c\!\left(\frac{v_a-v_-}{v_+-v_-}\right),\label{eq:speed-normalization}\\
 \tilde Q_a&=c\!\left(\frac{Q_a-Q_-}{Q_+-Q_-}\right).\label{eq:quality-normalization}
\end{align}
\end{subequations}
The normalized window has unit area.

Let $(x_i,y_i)_{i=1}^n$ be the positive nondominated normalized points, ordered by increasing $x_i$, with $x_0=0$. Their rectangle union has area
\begin{equation}
 A(S)=\sum_{i=1}^{n}(x_i-x_{i-1})y_i,
 \label{eq:area-staircase}
\end{equation}
with $A(\varnothing)=0$. In Table~\ref{tab:area}, $S_0$ contains only the two standalone AR endpoints of the tested pair: B and L for LlamaGen, and 113M and 3B for FlexAR. Each method contributes its measured configurations $S_m$. We report total area $100A(S_0\cup S_m)$ and absolute added area $100\Delta A_m$ in percentage points, with $\Delta A_m$ defined in Equation~\ref{eq:area-gain}. All methods share the same endpoints and evaluation window; overlapping regions are counted once. Other family models and connecting lines are excluded.

\end{document}